\documentclass[letterpaper]{article}%
\usepackage[preprint]{aaai2027}%
\usepackage[hyphens]{url}%
\usepackage{graphicx}%
\usepackage{natbib}%
\usepackage{caption}%
\usepackage{algorithm}
\usepackage{algorithmic}
\usepackage{multirow}

\usepackage{newfloat}
\usepackage{listings}
\DeclareCaptionStyle{ruled}{labelfont=normalfont,labelsep=colon,strut=off}%
\floatstyle{ruled}
\newfloat{listing}{tb}{lst}{}
\floatname{listing}{Listing}

\usepackage{booktabs}

\usepackage{amsmath}
\usepackage{amssymb}

\newcommand{\Zv}{\mathbf{Z}}
\newcommand{\Xv}{\mathbf{X}}
\newcommand{\Yv}{\mathbf{Y}}
\newcommand{\Rv}{\mathbf{R}}
\newcommand{\vv}{\mathbf{v}}
\newcommand{\Sset}{\boldsymbol{\mathcal{S}}}
\newcommand{\Tset}{\boldsymbol{\mathcal{T}}}
\newcommand{\K}{\mathcal{K}}
\newcommand{\spm}[1]{{\scriptsize\,$\pm$\,#1}}

\title{PairFlow: Joint Distribution-Guided Dataset Distillation for Image Restoration}
\author{
    Hwalmin Lee\equalcontrib,
    Minkyung Kim\equalcontrib,
    Jae-Young Yim,
    Jae-Young Sim\corresponding
}
\affiliations{
    Ulsan National Institute of Science and Technology (UNIST), Ulsan, Republic of Korea\\
    \{leehwalmin, mkkim23, yimjae0, jysim\}@unist.ac.kr
}

\begin{document}

\maketitle

\begin{abstract}
Dataset distillation compresses a large training dataset into a compact synthetic set to reduce the computational cost of training deep networks. While this paradigm has been widely studied for image classification, it has rarely been explored for image restoration because degraded and clean image pairs must be synthesized jointly while preserving pixel-wise spatial correspondence. In this paper, we propose PairFlow, the first dataset distillation framework for general image restoration tasks. PairFlow performs joint distribution-guided pair generation using a rectified flow trained on channel-wise concatenated degraded-clean image pairs, enabling both sides to be generated simultaneously as a single sample while preserving their spatial correspondence. During sampling, a joint maximum mean discrepancy objective with a product kernel over the degraded and clean feature spaces provides energy guidance, reducing the discrepancy between the joint distributions of the synthetic and original datasets. Experiments on raindrop removal, low-light enhancement, and dehazing demonstrate that PairFlow consistently outperforms existing dataset distillation and coreset selection methods across a wide range of condensation ratios.
\end{abstract}

\section{Introduction}\label{introduction}

\begin{figure}[t]
\centering
\includegraphics[width=1.0\linewidth]{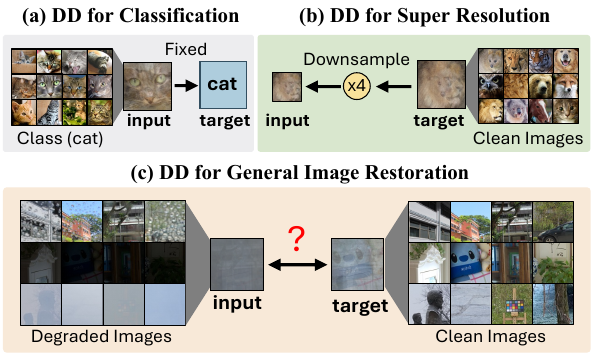}
\caption{Dataset distillation settings for (a)~classification, (b)~super-resolution, and (c)~general image restoration.}
\label{figure1}
\end{figure}

Dataset distillation (DD)~\cite{dd} offers a promising way to alleviate the burden of training deep neural networks by compressing the original training dataset into a compact synthetic dataset. This reduces the training cost while keeping the performance of models trained on the synthetic data close to that of models trained on the original data.
DD has been studied primarily for the image classification task, where each image is associated with a single semantic label and the goal is to synthesize a small set of labeled images, as shown in Figure~\ref{figure1}(a).
Because the label is a static annotation, dataset distillation only needs to synthesize the images, leaving the labels unchanged.

Image restoration, which recovers a clean image from a degraded observation, has advanced considerably with the adoption of deep learning~\cite{ir, restormer, bioir}. Training a restoration model also remains computationally expensive, because it typically requires optimizing a large network on numerous high-resolution image pairs, each consisting of a degraded image and its clean counterpart. This naturally motivates DD as a data-centric direction toward reducing the training cost of image restoration. However, image restoration is a pixel-wise dense regression task in which every pixel of the degraded input is mapped to a corresponding pixel in the clean target. Extending DD to image restoration, therefore, introduces two difficulties that do not arise in classification. First, the spatial correspondence between the degraded side and its clean side should be preserved during synthesis, meaning that any change to one side demands a spatially corresponding change in the other side. Second, each side has distinct distributional characteristics. Representing one side does not guarantee adequate representation of the other side. Therefore, the synthetic pairs should faithfully capture the distributions of both the degraded and clean sides simultaneously.

Prior work on DD for image restoration~\cite{gsdd} is confined to super-resolution, where these two challenges do not arise to the same extent. As shown in Figure~\ref{figure1}(b), a degraded low-resolution input is deterministically generated from a clean image through an operator such as bicubic downsampling. Therefore, synthesizing only the clean images is sufficient, as the corresponding paired images can be obtained by subsequently applying the deterministic operator. Moreover, such downsampling does not substantially alter the statistical properties of the clean images. Leveraging these properties, the prior work synthesizes the clean images via distribution matching and completes each pair by applying the downsampling operator.
In contrast, as illustrated in Figure~\ref{figure1}(c), the degradation processes in general image restoration tasks are not always deterministic, making it difficult to derive one side of a pair from the other side. Moreover, certain degradations can cause the distributions of degraded and clean images to diverge substantially, such that the representativeness achieved for one side does not necessarily transfer to the other side.

To address these challenges, we propose a novel DD framework for general image restoration, referred to as PairFlow, that synthesizes each degraded-clean image pair as a single sample. Specifically, PairFlow trains a rectified flow~\cite{retifiedflow}, a generative model that learns a direct transport from noise to data, on channel-wise concatenated degraded-clean image pairs in pixel space. As a result, the two sides are generated jointly on a shared spatial grid, establishing their spatial correspondence by construction. Furthermore, PairFlow formulates representativeness by minimizing the discrepancy between the joint distribution of degraded-clean pairs in the synthetic set and that in the original dataset in feature space. This objective is realized using joint maximum mean discrepancy (JMMD)~\cite{JMMD} with a product kernel, which is applied as guidance during generation so that each sampled pair brings the two distributions closer. Experimental results show that PairFlow consistently outperforms existing coreset selection and dataset distillation baselines on diverse image restoration tasks.
Our contributions are summarized as follows:
\begin{itemize}
\item To the best of our knowledge, we are the first to study DD for general image restoration, addressing the challenges of preserving spatial correspondence and ensuring representativeness between degraded and clean images.
\item We propose a DD method that jointly generates degraded-clean pairs with a rectified flow, and guides the sampling with a JMMD objective.
\item Experiments on low-light enhancement, raindrop removal, and dehazing show consistent improvements over existing coreset selection and dataset distillation methods.
\end{itemize}

\section{Related Work}\label{related_work}

\subsection{Dataset Distillation}\label{dataset_distillation}
Dataset distillation (DD) compresses a large training set into a few synthetic samples on which a model trains to match one trained on the full set. Unlike coreset selection~\cite{kcenter, herding}, which can only pick from existing samples, DD optimizes the synthetic data directly by aligning training signals between the two sets. Gradient matching~\cite{dc} and trajectory matching~\cite{mtt1} align the gradients or optimization paths induced by training, but both must repeatedly train a network on the synthetic set, which is computationally expensive. Distribution matching (DM)~\cite{dm} avoids this inner loop by directly matching the feature distributions of the two sets, making it well suited to high-resolution data. GSDD~\cite{gsdd} brings DM to image restoration on this basis, but its scope remains limited to image super-resolution.

A more recent line of work synthesizes distilled samples with pretrained generative models such as rectified flow~\cite{retifiedflow} and diffusion~\cite{diffusion}. Minimax Diffusion~\cite{minimax} finetunes the generator to balance representativeness against diversity, while other methods keep the generator fixed and steer it via energy-guided sampling~\cite{eg_egsde, eg_dps, eg_flow}. The guiding energy is defined by either distributional criteria, such as mode centroids~\cite{guided_mode}, feature representativeness~\cite{guided_rep}, and manifold consistency~\cite{guided_manifold}, or training-aware criteria, such as influence scores~\cite{guided_influence} and learnability~\cite{guided_learnability}. All of these methods were developed for classification, where the label is fixed and only the input is synthesized. Image restoration differs, as the target is itself an image with its own distribution that must be synthesized jointly with the input.

\subsection{Image Restoration}\label{image_restoration}
Image restoration recovers a clean image from a degraded observation, covering a broad range of degradation types such as low resolution, noise, blur, low illumination, raindrops, and haze. The adoption of deep learning has raised the demand for large-scale paired training data, and a dedicated benchmark has been built for each degradation type, including DIV2K~\cite{data_div2k} for super-resolution, SIDD~\cite{data_sidd} for denoising, RealBlur~\cite{data_blur} for deblurring, LOL~\cite{data_lol} for low-light enhancement, AGAN~\cite{data_agan} for raindrop removal, and D-HAZE~\cite{data_dhaze} for dehazing. Apart from super-resolution, the degradation processes are not simple to reproduce, so their paired data is acquired in a controlled manner.

In terms of model architecture, research has centered on general backbones that apply across restoration tasks. These include the Transformer-based Restormer~\cite{restormer} and the convolution-based NAFNet~\cite{nafnet} and ConvIR~\cite{convir}, as well as the more recent BioIR~\cite{bioir}, which incorporates biologically inspired components. Training such networks becomes costly as the number of paired samples grows.

\section{Proposed Method}\label{proposed_method}

We formulate the two key challenges of dataset distillation for image restoration as maintaining spatial correspondence and ensuring representativeness of both sides.
To address these, we propose PairFlow, a framework that combines joint pair generation with JMMD-guided sampling.

\subsection{Problem Formulation}\label{problem_formulation}

Dataset distillation synthesizes a compact set $\Sset$ of $M$ samples from a large dataset $\Tset$ of $N$ samples, with $M \ll N$. In image restoration, a sample consists of a degraded input $\Xv \in \mathbb{R}^{C \times H \times W}$ and a clean target $\Yv \in \mathbb{R}^{C \times H \times W}$ of the same size, so the two sets are given by $\Tset=\{(\Xv_i,\Yv_i)\}_{i=1}^{N}$ and $\Sset=\{(\Xv'_j,\Yv'_j)\}_{j=1}^{M}$. The degradation process transforms the clean image at each spatial location, so the degraded input and clean target share a pixel-wise spatial correspondence.
However, when constructing $\Sset$, the degradation is not easily reducible to a deterministic operator, so one side cannot be readily derived from the other, making spatial correspondence a nontrivial constraint to maintain.

\begin{figure}[t]
\centering
\includegraphics[width=1.0\linewidth]{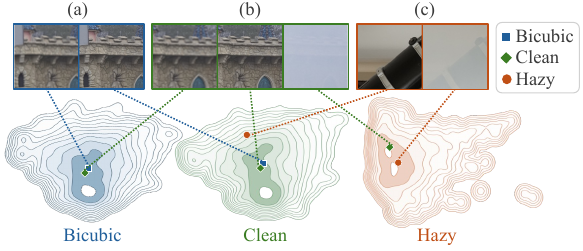}
\caption{
  Feature distributions of bicubic-downsampled, clean, and hazy images, projected onto a shared 2D embedding. (a)--(c) show the samples closest to the mean of the bicubic-downsampled, clean, and hazy distributions, respectively, each shown with its paired counterparts.
  }
\label{figure2}
\end{figure}

From the perspective of distribution matching (DM)~\cite{dm}, the synthetic set is optimized to represent the feature distribution of the original set. In image restoration, however, each sample consists of a degraded-clean pair, and both sides should be adequately represented. Figure~\ref{figure2} compares the feature distributions and mean samples of the degraded and clean sides across different degradation types. For super-resolution, the feature distributions of the bicubic-downsampled and clean sides are highly similar, and representativeness achieved for one side naturally extends to the other. In contrast, for other image restoration tasks, the two sides can differ substantially, so representativeness achieved for one side does not necessarily transfer to the other. We therefore formulate representativeness in image restoration as minimizing the discrepancy between the joint distribution of degraded-clean pairs in $\Sset$ and that in $\Tset$. Specifically, we measure this discrepancy using a joint maximum mean discrepancy (JMMD)~\cite{JMMD}, defined as
\begin{equation}
  \mathcal{D}(\Sset, \Tset) = \K(\Sset, \Sset) + \K(\Tset, \Tset) - 2\,\K(\Sset, \Tset),
\label{equation1}
\end{equation}
where $\K(\cdot,\cdot)$ is a mean product kernel,
\begin{equation}
  \K(\Tset, \Sset) = \frac{1}{|\Tset|\,|\Sset|} \sum_{i=1}^{|\Tset|} \sum_{j=1}^{|\Sset|} k_{\sigma_x}(\Xv_i, \Xv'_j)\, k_{\sigma_y}(\Yv_i, \Yv'_j).
\label{equation2}
\end{equation}
Here, $k_\sigma(\mathbf{a}, \mathbf{b}) = \exp(-\|\phi(\mathbf{a})-\phi(\mathbf{b})\|_2^2 / 2\sigma^2)$ is a Gaussian kernel with a feature extractor $\phi$ and a bandwidth $\sigma$. Since the two Gaussian kernels are multiplied, the product is large only when a synthetic pair is close to an original pair on both the degraded and clean sides in feature space.

\begin{figure*}[t]
\centering
\includegraphics[width=2.1\columnwidth]{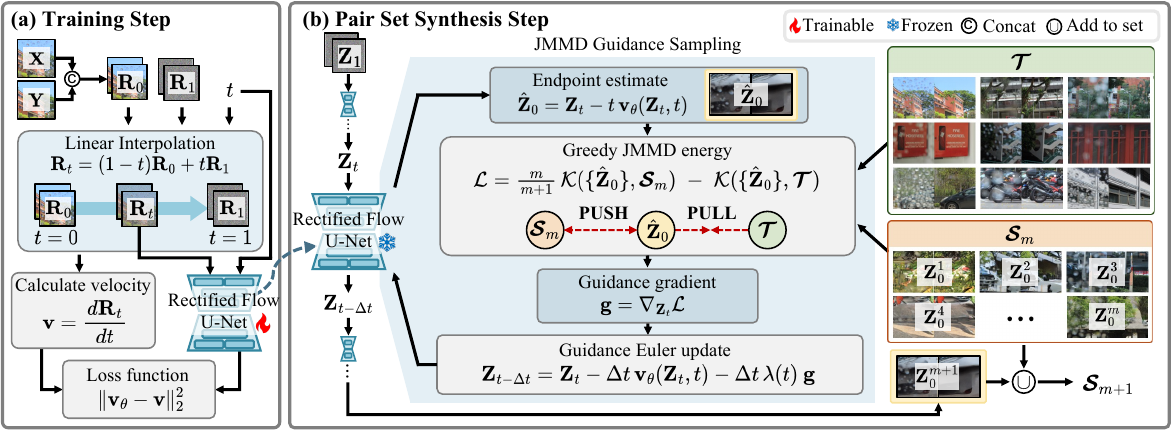}
\caption{
Overview of PairFlow.
(a) The training step, where a rectified flow is learned on degraded-clean pairs.
(b) The synthesis step, where the coreset is constructed via JMMD-guided sampling.
}
\label{figure3}
\end{figure*}

\begin{table*}[t]
\centering
\small
\setlength{\tabcolsep}{2pt}
\begin{tabular}{l l lll lll lll}
\specialrule{1pt}{2pt}{2pt}
\multirow{2}{*}{Method} & \multirow{2}{*}{Metric}
& \multicolumn{3}{c}{LOL}
& \multicolumn{3}{c}{AGAN}
& \multicolumn{3}{c}{D-HAZE} \\
\cmidrule(lr){3-5}
\cmidrule(lr){6-8}
\cmidrule(lr){9-11}
&
& \multicolumn{1}{c}{0.5\%}
& \multicolumn{1}{c}{1\%}
& \multicolumn{1}{c}{2\%}
& \multicolumn{1}{c}{0.5\%}
& \multicolumn{1}{c}{1\%}
& \multicolumn{1}{c}{2\%}
& \multicolumn{1}{c}{0.5\%}
& \multicolumn{1}{c}{1\%}
& \multicolumn{1}{c}{2\%} \\
\midrule \midrule

\multirow{2}{*}{Random}
 & PSNR
 & 18.34 {\scriptsize$\pm$0.22}
 & 18.63 {\scriptsize$\pm$0.22}
 & 19.78 {\scriptsize$\pm$0.35}
 & \underline{27.45} {\scriptsize$\pm$0.09}
 & 28.21 {\scriptsize$\pm$0.11}
 & 28.80 {\scriptsize$\pm$0.11}
 & \textbf{15.93} {\scriptsize$\pm$0.23}
 & \underline{15.99} {\scriptsize$\pm$0.12}
 & 15.81 {\scriptsize$\pm$0.17} \\
 & SSIM
 & 0.747 {\scriptsize$\pm$0.005}
 & 0.757 {\scriptsize$\pm$0.005}
 & 0.770 {\scriptsize$\pm$0.003}
 & \underline{0.878} {\scriptsize$\pm$0.002}
 & 0.889 {\scriptsize$\pm$0.002}
 & \underline{0.898} {\scriptsize$\pm$0.002}
 & \textbf{0.534} {\scriptsize$\pm$0.004}
 & 0.543 {\scriptsize$\pm$0.005}
 & 0.550 {\scriptsize$\pm$0.005} \\
\specialrule{0.1pt}{2pt}{2pt}

\multirow{2}{*}{Herding}
 & PSNR
 & 18.37 {\scriptsize$\pm$0.28}
 & 18.64 {\scriptsize$\pm$0.34}
 & \underline{19.89} {\scriptsize$\pm$0.21}
 & 27.17 {\scriptsize$\pm$0.18}
 & 28.13 {\scriptsize$\pm$0.02}
 & \underline{28.81} {\scriptsize$\pm$0.11}
 & 15.43 {\scriptsize$\pm$0.09}
 & 15.79 {\scriptsize$\pm$0.28}
 & 15.89 {\scriptsize$\pm$0.22} \\
 & SSIM
 & \underline{0.747} {\scriptsize$\pm$0.005}
 & \underline{0.761} {\scriptsize$\pm$0.005}
 & 0.772 {\scriptsize$\pm$0.002}
 & 0.876 {\scriptsize$\pm$0.001}
 & 0.887 {\scriptsize$\pm$0.003}
 & 0.894 {\scriptsize$\pm$0.001}
 & \underline{0.533} {\scriptsize$\pm$0.006}
 & \underline{0.549} {\scriptsize$\pm$0.010}
 & \underline{0.556} {\scriptsize$\pm$0.004} \\
\specialrule{0.1pt}{2pt}{2pt}

\multirow{2}{*}{K-Center}
 & PSNR
 & 18.63 {\scriptsize$\pm$0.30}
 & 18.64 {\scriptsize$\pm$0.39}
 & 19.37 {\scriptsize$\pm$0.19}
 & 26.13 {\scriptsize$\pm$0.20}
 & 27.94 {\scriptsize$\pm$0.20}
 & 28.51 {\scriptsize$\pm$0.10}
 & 12.92 {\scriptsize$\pm$0.21}
 & 14.73 {\scriptsize$\pm$0.31}
 & 15.58 {\scriptsize$\pm$0.24} \\
 & SSIM
 & 0.738 {\scriptsize$\pm$0.004}
 & 0.752 {\scriptsize$\pm$0.007}
 & 0.762 {\scriptsize$\pm$0.003}
 & 0.869 {\scriptsize$\pm$0.003}
 & 0.885 {\scriptsize$\pm$0.004}
 & 0.894 {\scriptsize$\pm$0.003}
 & 0.481 {\scriptsize$\pm$0.011}
 & 0.488 {\scriptsize$\pm$0.010}
 & 0.517 {\scriptsize$\pm$0.005} \\
\specialrule{0.8pt}{2pt}{2pt}

\multirow{2}{*}{DC}
 & PSNR
 & 18.39 {\scriptsize$\pm$0.23}
 & 18.96 {\scriptsize$\pm$0.22}
 & 19.70 {\scriptsize$\pm$0.32}
 & 25.19 {\scriptsize$\pm$0.24}
 & 26.89 {\scriptsize$\pm$0.16}
 & 28.19 {\scriptsize$\pm$0.12}
 & \underline{15.64} {\scriptsize$\pm$0.19}
 & 15.86 {\scriptsize$\pm$0.13}
 & \underline{15.96} {\scriptsize$\pm$0.19} \\
 & SSIM
 & 0.743 {\scriptsize$\pm$0.004}
 & 0.742 {\scriptsize$\pm$0.006}
 & 0.764 {\scriptsize$\pm$0.001}
 & 0.852 {\scriptsize$\pm$0.004}
 & 0.874 {\scriptsize$\pm$0.005}
 & 0.892 {\scriptsize$\pm$0.002}
 & 0.504 {\scriptsize$\pm$0.007}
 & 0.525 {\scriptsize$\pm$0.012}
 & 0.546 {\scriptsize$\pm$0.012} \\
\specialrule{0.1pt}{2pt}{2pt}

\multirow{2}{*}{DM}
 & PSNR
 & 16.45 {\scriptsize$\pm$0.28}
 & 17.26 {\scriptsize$\pm$0.36}
 & 18.05 {\scriptsize$\pm$0.29}
 & 25.71 {\scriptsize$\pm$0.07}
 & 27.03 {\scriptsize$\pm$0.16}
 & 28.22 {\scriptsize$\pm$0.19}
 & 15.15 {\scriptsize$\pm$0.20}
 & 15.20 {\scriptsize$\pm$0.07}
 & 14.91 {\scriptsize$\pm$0.14} \\
 & SSIM
 & 0.586 {\scriptsize$\pm$0.014}
 & 0.623 {\scriptsize$\pm$0.004}
 & 0.653 {\scriptsize$\pm$0.003}
 & 0.823 {\scriptsize$\pm$0.006}
 & 0.860 {\scriptsize$\pm$0.007}
 & 0.889 {\scriptsize$\pm$0.002}
 & 0.496 {\scriptsize$\pm$0.011}
 & 0.516 {\scriptsize$\pm$0.004}
 & 0.508 {\scriptsize$\pm$0.006} \\
\specialrule{0.8pt}{2pt}{2pt}

\multirow{2}{*}{Minimax$^{*}$}
 & PSNR
 & \underline{18.67} {\scriptsize$\pm$0.26}
 & \underline{19.15} {\scriptsize$\pm$0.21}
 & 19.61 {\scriptsize$\pm$0.27}
 & 27.37 {\scriptsize$\pm$0.11}
 & \underline{28.32} {\scriptsize$\pm$0.07}
 & 28.74 {\scriptsize$\pm$0.09}
 & 14.95 {\scriptsize$\pm$0.10}
 & 14.96 {\scriptsize$\pm$0.20}
 & 15.79 {\scriptsize$\pm$0.16} \\
 & SSIM
 & 0.741 {\scriptsize$\pm$0.003}
 & 0.760 {\scriptsize$\pm$0.005}
 & \underline{0.774} {\scriptsize$\pm$0.005}
 & 0.878 {\scriptsize$\pm$0.001}
 & \underline{0.890} {\scriptsize$\pm$0.002}
 & 0.896 {\scriptsize$\pm$0.001}
 & 0.517 {\scriptsize$\pm$0.004}
 & 0.517 {\scriptsize$\pm$0.005}
 & 0.525 {\scriptsize$\pm$0.006} \\
\specialrule{0.1pt}{2pt}{2pt}

\multirow{2}{*}{\textbf{Proposed}}
 & PSNR
 & \textbf{19.57} {\scriptsize$\pm$0.36}
 & \textbf{19.73} {\scriptsize$\pm$0.27}
 & \textbf{20.04} {\scriptsize$\pm$0.24}
 & \textbf{27.50} {\scriptsize$\pm$0.12}
 & \textbf{28.41} {\scriptsize$\pm$0.05}
 & \textbf{28.91} {\scriptsize$\pm$0.05}
 & 15.53 {\scriptsize$\pm$0.15}
 & \textbf{16.11} {\scriptsize$\pm$0.28}
 & \textbf{16.01} {\scriptsize$\pm$0.06} \\
 & SSIM
 & \textbf{0.752} {\scriptsize$\pm$0.002}
 & \textbf{0.766} {\scriptsize$\pm$0.002}
 & \textbf{0.775} {\scriptsize$\pm$0.002}
 & \textbf{0.881} {\scriptsize$\pm$0.002}
 & \textbf{0.892} {\scriptsize$\pm$0.002}
 & \textbf{0.900} {\scriptsize$\pm$0.001}
 & 0.514 {\scriptsize$\pm$0.009}
 & \textbf{0.553} {\scriptsize$\pm$0.014}
 & \textbf{0.560} {\scriptsize$\pm$0.010} \\
\midrule \midrule

\multirow{2}{*}{FULL}
 & PSNR
 & \multicolumn{3}{c}{22.82 {\scriptsize$\pm$0.15}}
 & \multicolumn{3}{c}{30.57 {\scriptsize$\pm$0.08}}
 & \multicolumn{3}{c}{16.42 {\scriptsize$\pm$0.03}} \\
 & SSIM
 & \multicolumn{3}{c}{0.848 {\scriptsize$\pm$0.004}}
 & \multicolumn{3}{c}{0.918 {\scriptsize$\pm$0.001}}
 & \multicolumn{3}{c}{0.575 {\scriptsize$\pm$0.006}} \\
\specialrule{1pt}{1pt}{2pt}
\end{tabular}
\caption{
Comparison of PairFlow with coreset selection and
dataset distillation methods on LOL, AGAN, and D-HAZE
at condensation ratios of 0.5\%, 1\%, and 2\%.
Results are reported as mean $\pm$ standard deviation.
The best and second-best results are highlighted in
\textbf{bold} and \underline{underline}, respectively.
$^{*}$Minimax objective adapted to the
PairFlow generator.
}
\label{table1}
\end{table*}

\begin{table*}[h!]
\centering
\small
\setlength{\tabcolsep}{3.0pt}
\renewcommand{\arraystretch}{0.9}
\begin{tabular}{l l *{12}{c}}
\toprule
\multirow{2}{*}{Method}
& \multirow{2}{*}{Metric}
& \multicolumn{4}{c}{LOL}
& \multicolumn{4}{c}{AGAN}
& \multicolumn{4}{c}{D-HAZE} \\
\cmidrule(lr){3-6}
\cmidrule(lr){7-10}
\cmidrule(lr){11-14}
&
& ConvIR & NAFNet & BioIR & Restormer
& ConvIR & NAFNet & BioIR & Restormer
& ConvIR & NAFNet & BioIR & Restormer \\
\midrule \midrule
\multirow{2}{*}{Random}
& PSNR
& 18.63 & 17.99 & 17.99 & 18.66
& 28.21 & 27.03 & 27.46 & 26.69
& \underline{15.99} & \textbf{15.53} & \underline{15.37} & \underline{15.22} \\
& SSIM
& 0.757 & \underline{0.680} & 0.750 & 0.725
& 0.889 & 0.859 & 0.876 & 0.861
& 0.543 & \textbf{0.528} & 0.515 & 0.438 \\
\specialrule{0.1pt}{1pt}{2pt}
\multirow{2}{*}{Herding}
& PSNR
& 18.64 & 17.43 & 17.81 & 18.81
& 28.13 & 26.94 & 27.53 & 27.00
& 15.79 & 15.21 & 15.04 & 15.13 \\
& SSIM
& \underline{0.761} & 0.669 & \underline{0.750} & \underline{0.728}
& 0.887 & 0.863 & 0.880 & 0.870
& \underline{0.549} & 0.492 & \underline{0.518} & 0.437 \\
\specialrule{0.1pt}{1pt}{2pt}
\multirow{2}{*}{K-Center}
& PSNR
& 18.64 & 17.48 & \underline{18.53} & \textbf{19.28}
& 27.94 & 26.41 & 26.80 & 25.44
& 14.73 & 14.14 & 14.11 & 14.36 \\
& SSIM
& 0.752 & 0.665 & 0.749 & 0.726
& 0.885 & 0.855 & 0.874 & 0.847
& 0.488 & 0.457 & 0.479 & 0.441 \\
\specialrule{0.8pt}{1pt}{2pt}
\multirow{2}{*}{DC}
& PSNR
& 18.96 & \textbf{18.59} & 18.37 & 18.57
& 26.89 & 25.28 & 27.46 & 25.52
& 15.86 & 14.80 & 15.21 & 14.54 \\
& SSIM
& 0.742 & \textbf{0.717} & 0.750 & 0.711
& 0.874 & 0.840 & 0.877 & 0.849
& 0.525 & 0.470 & 0.492 & 0.331 \\
\specialrule{0.1pt}{1pt}{2pt}
\multirow{2}{*}{DM}
& PSNR
& 17.26 & 16.97 & 15.98 & 16.94
& 27.03 & 25.97 & 26.36 & 25.78
& 15.20 & 15.24 & 15.06 & 15.13 \\
& SSIM
& 0.623 & 0.618 & 0.612 & 0.646
& 0.860 & 0.810 & 0.845 & 0.820
& 0.516 & 0.460 & 0.496 & 0.416 \\
\specialrule{0.8pt}{1pt}{2pt}
\multirow{2}{*}{Minimax$^{*}$}
& PSNR
& \underline{19.15} & 18.01 & 17.48 & 18.84
& \underline{28.32} & \underline{27.33} & \underline{27.58} & \textbf{27.67}
& 14.96 & 14.81 & 14.32 & 14.44 \\
& SSIM
& 0.760 & 0.662 & 0.689 & \textbf{0.730}
& \underline{0.890} & \underline{0.869} & \underline{0.881} & \underline{0.878}
& 0.517 & 0.490 & 0.501 & \underline{0.444} \\
\specialrule{0.1pt}{1pt}{2pt}
\multirow{2}{*}{\textbf{Proposed}}
& PSNR
& \textbf{19.73} & \underline{18.30} & \textbf{18.88} & \underline{19.13}
& \textbf{28.41} & \textbf{27.34} & \textbf{27.61} & \underline{27.36}
& \textbf{16.11} & \underline{15.30} & \textbf{15.40} & \textbf{15.25} \\
& SSIM
& \textbf{0.766} & 0.671 & \textbf{0.757} & 0.718
& \textbf{0.892} & \textbf{0.873} & \textbf{0.882} & \textbf{0.880}
& \textbf{0.553} & \underline{0.495} & \textbf{0.537} & \textbf{0.470} \\
\specialrule{0.8pt}{1pt}{2pt}
\end{tabular}
\caption{
Cross-architecture results at a 1\% condensation ratio. Results are reported as the mean over five runs.%
}
\label{table2}
\end{table*}

\subsection{Joint Pair Generation with Rectified Flow}\label{joint_pair_generation_with_rectified_flow}

Our goal is to synthesize a degraded input together with its clean target while preserving the spatial correspondence between them. A similar need arises in conditional image generation tasks such as inpainting, colorization, and image editing, where the generated output needs to stay spatially aligned with a given input. These tasks concatenate the input with the generation target along the channel dimension and feed both into a diffusion or flow-based model, so that the two are processed on a shared spatial grid throughout the iterative generation and remain aligned~\cite{sr3, palette, instructpix2pix}. In these tasks, however, only the target side is generated while the input side is fixed as a condition.

PairFlow adopts the same channel-wise concatenation to preserve spatial correspondence. Unlike conditional generation, however, dataset distillation for image restoration provides neither the degraded nor the clean side in advance. Therefore, PairFlow employs rectified flow~\cite{retifiedflow} to jointly synthesize the degraded and clean sides as a single sample. Rectified flow is a generative model that defines a linear path between noise and data, learns the constant velocity along this path, and generates data by integrating the learned velocity field from noise to data.

PairFlow is trained on $\Tset$, with each pair concatenated into a single tensor
\begin{equation}
\Rv_0=[\Xv,\Yv]\in\mathbb{R}^{2C\times H\times W}, \qquad \Rv_0\sim p(\Xv,\Yv),
\label{equation3}
\end{equation}
where $H$ and $W$ are the image height and width, and $p(\Xv,\Yv)$ denotes the joint distribution of the original pairs $(\Xv,\Yv) \in \Tset$. In conditional generation, the input image is fixed as the condition, so noise is added only to the generation target. In our task, however, neither the degraded nor the clean side is given in advance. PairFlow therefore applies Gaussian noise $\Rv_1\sim\mathcal{N}(\mathbf{0},\mathbf{I})$, sampled with the same dimensionality as $\Rv_0$, to the full $2C$-channel tensor, generating both sides from scratch. The path connecting $\Rv_0$ and $\Rv_1$ is defined by linear interpolation,
\begin{equation}
\Rv_t=(1-t)\Rv_0+t\Rv_1, \qquad t\in[0,1],
\label{equation4}
\end{equation}
and the velocity along this path is constant, $d\Rv_t/dt = \Rv_1 - \Rv_0$. A velocity network $\vv_\theta(\Rv_t, t)$ is trained to predict this velocity by minimizing
\begin{equation}
\min_{\theta}\; \mathbb{E}_{\Rv_0, \Rv_1, t}\big[\, \|\vv_\theta(\Rv_t, t) - (\Rv_1 - \Rv_0)\|_2^2 \,\big],
\label{equation5}
\end{equation}
where $t\sim\mathcal{U}(0, 1)$, as illustrated in Figure~\ref{figure3}(a).

Once trained, $\vv_\theta$ can be used to reverse this path and generate a sample. Starting from $\Zv_1\sim\mathcal{N}(\mathbf{0},\mathbf{I})$ at $t=1$, it predicts the direction toward data at each step, progressively recovering both sides. With $S$ steps of size $\Delta t=1/S$, each reverse step is
\begin{equation}
\Zv_{t-\Delta t}=\Zv_t - \Delta t\,\vv_{\theta}(\Zv_{t},t), \quad t\in\{1,1-\Delta t,\ldots,\Delta t\}.
\label{equation6}
\end{equation}
We denote the generation trajectory by $\Zv$ rather than $\Rv$, since it is obtained from a finite integration of the fixed $\vv_\theta$ and is therefore an approximation of a sample from $p(\Xv,\Yv)$. The final state $\Zv_0=[\Xv',\Yv']\in\mathbb{R}^{2C\times H\times W}$ is split along the channel dimension to obtain the synthetic pair $(\Xv',\Yv')$.

This joint generation of both sides distinguishes PairFlow from conditional generation and, in turn, dictates the space in which generation should be performed. Conditional methods generate only the target side, so a single decoding step suffices, allowing some methods to operate in a compact latent space and leverage large pretrained models. In dataset distillation for image restoration, however, both the degraded and clean sides must be generated. A latent-space formulation would therefore require decoding the two sides separately. Because the encoder and decoder process each side independently, they provide no mechanism for preserving pixel-wise correspondence, causing the reconstructed sides to drift apart and lose the alignment present in the original pair. This misalignment directly undermines restoration supervision, which relies on exact pixel-wise correspondence. PairFlow therefore performs generation directly in pixel space, and we validate this design choice through ablation studies.

\begin{figure*}[t]
\centering
\includegraphics[width=2.1\columnwidth]{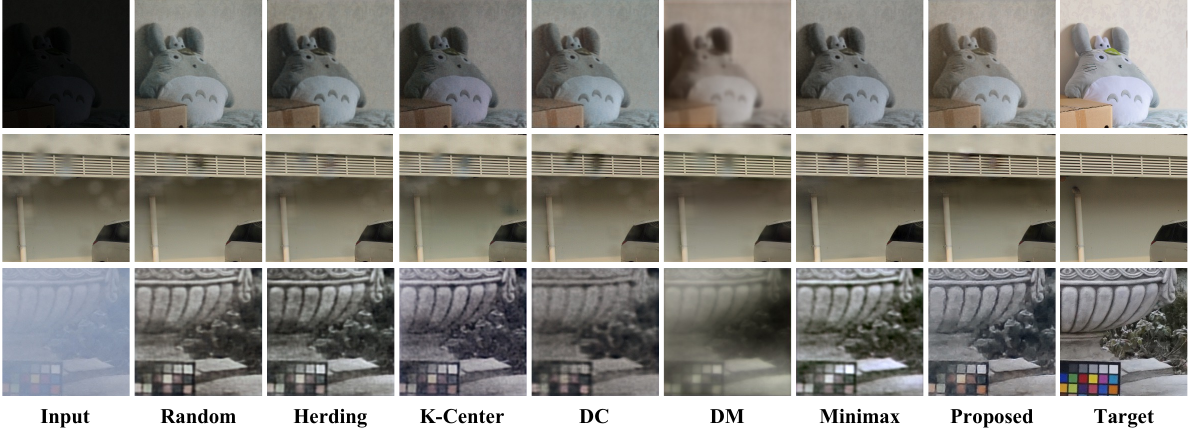}
\caption{
Qualitative comparison of restoration models trained on compact
datasets constructed by different methods.
From top to bottom, the rows show low-light enhancement on LOL,
raindrop removal on AGAN, and dehazing on D-HAZE.
}
\label{figure4}
\end{figure*}

\subsection{JMMD-Guided Sampling}\label{jmmd_guided_sampling}
The generation process described above produces each pair without considering $\Tset$ or the pairs already in $\Sset$, so it does not ensure that the synthetic set is representative of $\Tset$. As formulated in Eq.~(\ref{equation1}), we measure this representativeness by JMMD of the joint distribution of degraded-clean pairs between $\Sset$ and $\Tset$.
Since this objective is defined over the entire set, minimizing it requires jointly optimizing all $M$ high-resolution pairs, which is computationally prohibitive. We therefore construct $\Sset$ greedily, adding one pair at a time, as illustrated in Figure~\ref{figure3}(b).

Specifically, starting from $\Sset_0=\varnothing$, let $\Sset_m=\{\Zv_0^1,\ldots,\Zv_0^m\}$ denote the $m$ pairs selected after $m$ iterations. At each iteration $m=0,\ldots,M-1$, we seek the pair that minimizes JMMD after being added to the current set. We define this ideal next pair as
\begin{equation}
\Zv_0^{m+1} = \operatorname*{\arg\min}_{\Zv_0}\mathcal{D}\bigl(\Sset_m\cup\{\Zv_0\},\Tset\bigr).
\label{equation7}
\end{equation}
Since the current set $\Sset_m$ and the original dataset $\Tset$ are fixed, only the terms involving $\Zv_0$ affect the minimization in Eq.~(\ref{equation7}), so the discrepancy between the sets reduces to an objective that a single candidate pair must minimize. The resulting objective for the candidate pair is defined as follows:
\begin{equation}
  \mathcal{L}(\Zv_0; \Sset_m, \Tset)
  = \underbrace{\tfrac{m}{m+1}\,\K(\{\Zv_0\}, \Sset_m)}_{\text{redundancy}}
  \;-\;
  \underbrace{\K(\{\Zv_0\}, \Tset)}_{\text{representativeness}},
\label{equation8}
\end{equation}
where the full derivation is provided in the supplementary material. The representativeness term rewards similarity to the original pairs in $\Tset$, whereas the redundancy term penalizes similarity to the pairs already selected in $\Sset_m$. Minimizing $\mathcal{L}$ therefore favors a pair that represents $\Tset$ while complementing the current synthetic set.

To approximately solve Eq.~(\ref{equation7}), we use $\mathcal{L}$ to guide the PairFlow sampling process. At each reverse step, the velocity network predicts how the current noisy state $\Zv_t$ should move toward a degraded-clean pair, while the sampling trajectory is additionally adjusted to reduce $\mathcal{L}$. Guiding a pretrained sampling process with such an objective is known as energy-guided sampling~\cite{eg_egsde}. To determine how the current state should be adjusted to reduce $\mathcal{L}$, the objective must be evaluated at each reverse step. However, $\mathcal{L}$ is defined for the data endpoint $\Zv_0$, whereas $\Zv_t$ is an intermediate state that still contains noise. We therefore estimate the endpoint associated with $\Zv_t$ and evaluate $\mathcal{L}$ on this estimate, following common practice in guided generation~\cite{eg_dps,eg_mcg,eg_universal,eg_flow}. Using the velocity predicted at the current state, the endpoint at $t=0$ is estimated as $\hat{\Zv}_0 = \Zv_t - t\, \vv_{\theta}(\Zv_t, t)$, where $\hat{\Zv}_0$ denotes the predicted endpoint. We can then evaluate the objective as $\mathcal{L}(\hat{\Zv}_0;\Sset_m,\Tset)$ during sampling.

Using the predicted endpoint, the guided reverse update is defined as follows:
\begin{equation}
  \Zv_{t-\Delta t}
  = \Zv_t
  - \Delta t\, \vv_{\theta}(\Zv_t, t)
  - \Delta t\, \lambda(t)\, \nabla_{\Zv_t} \mathcal{L}(\hat{\Zv}_0; \Sset_m, \Tset),
\label{equation9}
\end{equation}
where $\lambda(t)$ is a time-dependent weight that controls the guidance strength, and the gradient is computed with respect to $\Zv_t$ through the predicted endpoint $\hat{\Zv}_0$. Because the velocity and the guidance gradient can have substantially different magnitudes that vary across reverse steps, a fixed guidance weight may produce inconsistent updates. We therefore define the time-dependent weight as follows:
\begin{equation}
  \lambda(t) = \lambda_0\,t \cdot
  \frac{\|\vv_{\theta}(\Zv_t, t)\|_2}
       {\|\nabla_{\Zv_t} \mathcal{L}(\hat{\Zv}_0; \Sset_m, \Tset)\|_2},
\label{equation10}
\end{equation}
where $\lambda_0>0$ is the base guidance strength. The norm ratio balances the magnitude of the guidance gradient with that of the velocity, while the factor $t$ gradually reduces the guidance as the sample approaches the endpoint. Applying the guided reverse updates produces $\Zv_0^{m+1}$ as an approximate solution to Eq.~(\ref{equation7}), which is added to the synthetic set as $\Sset_{m+1}=\Sset_m \cup \{\Zv_0^{m+1}\}$. Repeating this process for $M$ iterations yields the final synthetic set $\Sset_M$.

\section{Experiments}\label{experiments}

\subsection{Experimental Setup}\label{experimental_setup}

\paragraph{Datasets.}
We evaluate on three image restoration tasks. LOL~\cite{data_lol} is used for low-light enhancement, AGAN~\cite{data_agan} for raindrop removal, and D-HAZE~\cite{data_dhaze} for dehazing. All training images are cropped into $256 \times 256$ patches with a stride of 128, yielding 5,820 pairs for LOL, 12,915 pairs for AGAN, and 5,400 pairs for D-HAZE. For each dataset, we construct distilled sets at $0.5\%$, $1\%$, and
$2\%$ of the original training set.

\paragraph{Evaluation Protocol.}
We train four restoration architectures from scratch on each distilled set and evaluate on the original test split. ConvIR~\cite{convir}, NAFNet~\cite{nafnet}, BioIR~\cite{bioir}, and Restormer~\cite{restormer} all share the same training protocol. Each model is trained for 100 epochs with a batch size of 4 using AdamW, with a learning rate of $1\times10^{-4}$ for LOL and $5\times10^{-4}$ for AGAN and D-HAZE, and the gradient norm is clipped to 0.01. Each architecture uses the loss
function from its original work, specifically multi-scale loss for ConvIR, L1 loss for Restormer, PSNR loss for NAFNet, and FFT loss for BioIR. For each dataset, all methods, including full-data training, use the same training settings. We measure reconstruction quality against the clean images using PSNR and SSIM, and report their mean and standard deviation over five runs. Table~\ref{table1} reports ConvIR results across condensation ratios, and Table~\ref{table2} evaluates cross-architecture generalization at a 1\% condensation ratio.

\paragraph{Implementation Details.}
We train PairFlow for $10^5$ iterations with a batch size of 32, using AdamW with a learning rate of $1\times10^{-4}$ and an EMA decay of 0.999.
For both the JMMD kernel and the coreset selection baselines below, we use the same feature extractor, DISTS-inspired~\cite{DISTS} per-block mean/std statistics from VGG16~\cite{VGG} capturing structural and textural information.
For the JMMD product kernel, we apply a Gaussian kernel to the degraded and clean features separately, with a multi-scale bandwidth bank constructed via a median heuristic. We use 100 steps for sampling, and run all experiments on a single NVIDIA A100 80\,GB GPU. Further implementation details are provided in the supplementary material.

\subsection{Main Results}\label{main_results}

\paragraph{Comparison with Existing Methods.}
We compare against coreset selection methods: Random sampling, Herding~\cite{herding}, and K-Center~\cite{kcenter}, and dataset distillation methods: DC~\cite{dc}, DM~\cite{dm}, and Minimax~\cite{minimax}, which are adapted to operate on paired data. The implementation details for each method are described in the supplementary material.

Table~\ref{table1} reports the performance of models trained on compact sets at condensation ratios of 0.5\%, 1\%, and 2\%.
Coreset selection methods preserve real pairs but can only select existing samples, while conventional distillation methods do not model both requirements directly. Minimax$^{*}$, which applies its objective to the same PairFlow generator, isolates the effect of the distillation objective. By jointly generating degraded-clean pairs under JMMD guidance, PairFlow addresses both challenges, achieving the best results in 16 of the 18 settings across diverse restoration tasks and condensation ratios. These results validate the proposed restoration-specific formulation of dataset distillation.

\paragraph{Cross-Architecture Generalization.}
Table~\ref{table2} evaluates whether the training utility of each compact set transfers across architectures. The same sets constructed at a 1\% ratio are used to train ConvIR, NAFNet, BioIR, and Restormer, which cover different convolutional and Transformer-based designs. PairFlow achieves the best result in 17 of the 24 settings and ranks within the top two in 22. These results demonstrate that the generated pairs provide effective training data across a diverse range of restoration architectures.

\paragraph{Qualitative Comparison.}
Figure~\ref{figure4} compares restoration results of models trained on datasets constructed by different methods. PairFlow produces outputs that more closely resemble the clean targets across all three tasks. It better recovers illumination and image details on LOL, removes raindrop artifacts on AGAN, and restores contrast on
D-HAZE.%

\subsection{Ablation Studies}\label{ablation_studies}

\begin{table}[t]
\centering
\footnotesize
\newcommand{\cm}{\multirow{2}{*}{\checkmark}}
\setlength{\tabcolsep}{3.5pt}
\begin{tabular}{cccccccc}
\toprule
\multicolumn{2}{c}{Component} & \multicolumn{2}{c}{Kernel} & \multirow{2}{*}{Metric} & \multirow{2}{*}{LOL} & \multirow{2}{*}{AGAN} & \multirow{2}{*}{ D-HAZE} \\
\cmidrule(lr){1-2}\cmidrule(lr){3-4}
Deg & Clean & Single & Prod & & & & \\
\midrule
 & & & & PSNR & 18.73 & 28.13 & 15.87 \\
 & & & & SSIM & 0.758 & 0.888 & 0.542 \\
\cmidrule(lr){1-8}
\cm & & \cm & & PSNR & 19.39 & 28.08 & 16.01 \\
 & & & & SSIM & 0.764 & 0.890 & 0.548 \\
\cmidrule(lr){1-8}
 & \cm & \cm & & PSNR & 19.58 & 28.27 & 15.69 \\
 & & & & SSIM & 0.759 & 0.890 & 0.517 \\
\cmidrule(lr){1-8}
\cm & \cm & \cm & & PSNR & 18.90 & 28.39 & 16.10 \\
 & & & & SSIM & 0.758 & \textbf{0.894} & 0.545 \\
\midrule
\cm & \cm & & \cm & PSNR & \textbf{19.73} & \textbf{28.41} & \textbf{16.11} \\
 & & & & SSIM & \textbf{0.766} & 0.892 & \textbf{0.553} \\
\bottomrule
\end{tabular}
\caption{
Ablation of the components and kernel construction used for distribution matching at a 1\% condensation ratio. The first configuration denotes unguided sampling.
}
\label{table3}
\end{table}

\begin{table}[t]
\centering
\footnotesize
\setlength{\tabcolsep}{5pt}
\begin{tabular}{lcccccc}
\toprule
\multirow{2}{*}{Space} & \multicolumn{2}{c}{LOL} & \multicolumn{2}{c}{AGAN} & \multicolumn{2}{c}{D-HAZE} \\
\cmidrule(lr){2-3}\cmidrule(lr){4-5}\cmidrule(lr){6-7}
 & PSNR & SSIM & PSNR & SSIM & PSNR & SSIM \\
\midrule
Latent & 18.72 & 0.739 & 26.41 & 0.809 & 15.40 & 0.532 \\
Pixel  & \textbf{18.73} & \textbf{0.758} & \textbf{28.13} & \textbf{0.888} & \textbf{15.87} & \textbf{0.542} \\
\bottomrule
\end{tabular}
\caption{
Comparison of latent- and pixel-space implementations for joint pair synthesis at a 1\% condensation ratio.
}
\label{table4}
\end{table}
\begin{figure}[t]
\centering
\includegraphics[width=\linewidth]{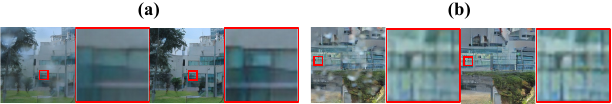}
\caption{Pixel correspondence comparison on AGAN: (a) latent-space variant, (b) our pixel-space PairFlow.}
\label{figure5}
\end{figure}

\begin{figure}[t]
\centering
\includegraphics[width=0.75\linewidth]{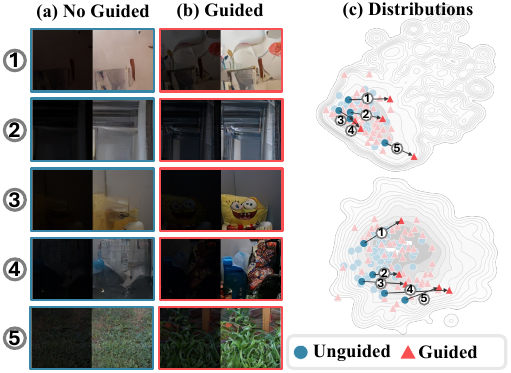}
\caption{
Qualitative and distributional effect of JMMD guidance on LOL at a 1\% condensation ratio.
Five examples sampled without and with JMMD guidance from the same initial noise.
Distributions of the degraded (top) and clean (bottom) components, with arrows tracing each example from its unguided (blue circle) to guided (red triangle) location.}
\label{figure6}
\end{figure}

\paragraph{Importance of Spatial Correspondence.}
We examine the importance of spatial correspondence by comparing two implementations of joint pair generation, both concatenating the degraded and clean sides along the channel dimension to model the pair as a single sample. The latent variant follows conditional generation methods that operate in a latent space to use large pretrained models, which we implement with a DiT~\cite{dit} that models the concatenated pair in latent space and decodes each side back to pixels. Since the encoder and decoder process each side independently, without regard to their pixel-wise correspondence, the two sides are reconstructed inconsistently and their alignment is lost. As shown in Figure~\ref{figure5}, this causes visible misalignment that lowers training performance, as reported in Table~\ref{table4}. PairFlow instead models the concatenated pair directly in pixel space and avoids this problem, showing that joint generation alone is not enough and both sides must stay spatially aligned in pixel space to provide valid supervision.

\paragraph{Effect of Joint Distribution Matching.}
Table~\ref{table3} examines how pair representativeness should be measured during guided sampling. The first row is unguided sampling, and the rest differ in which sides and kernel are used for the JMMD guidance. The single-side variants match only the degraded or only the clean side, while the two-side variants match both, either by concatenating the two features and applying one kernel, or by our product kernel that multiplies a separate kernel for each side. The single-side variants are inconsistent across datasets, showing that one side alone is not a reliable criterion for the whole pair. Matching both sides is thus necessary, but how they are combined matters. The concatenated kernel does not consistently improve over the single-side variants, whereas our product kernel performs best overall, confirming it as an effective design for matching both sides. Figure~\ref{figure6} visualizes the effect of our product-kernel guidance on LOL at a 1\% condensation ratio. There, the unguided (blue) points concentrate within a narrow region of both the degraded and clean feature distributions, whereas the guided (red) points spread more broadly across the real distribution. The five highlighted examples trace individual samples moving toward less-covered regions after JMMD guidance, consistent with the redundancy term in Eq.~(\ref{equation8}), and the guided samples also appear more realistic with more varied illumination levels.

\section{Conclusion}\label{conclusion}
We introduced a novel dataset distillation framework for general image restoration, addressing the two challenges of spatial correspondence and representativeness of degraded and clean images. We proposed PairFlow, which jointly generates concatenated degraded and clean images, and guides the sampling with a JMMD objective to make the synthetic set representative on both sides. Experiments across multiple restoration tasks demonstrate that the proposed method outperforms existing coreset selection and dataset distillation methods over various condensation ratios.

\bibliography{aaai2027}

\clearpage
\appendix
\twocolumn[\begin{center}\LARGE\bfseries Supplementary Material\end{center}\vspace{1.5em}]
\setcounter{figure}{0}\renewcommand{\thefigure}{S\arabic{figure}}
\setcounter{table}{0}\renewcommand{\thetable}{S\arabic{table}}

\renewcommand{\theequation}{S\arabic{equation}}

\setcounter{equation}{0}

\section{Derivation of Eq.~(\ref{equation8})}\label{supp_derivation}

We derive the candidate objective in Eq.~(\ref{equation8}) of the main paper from the greedy criterion in Eq.~(\ref{equation7}) of the main paper. At iteration $m+1$, a candidate pair $\Zv_0$ is added to the current set $\Sset_m$, where $|\Sset_m|=m$. By the JMMD~\cite{JMMD} definition in Eq.~(\ref{equation1}) of the main paper, the resulting objective can be decomposed into three standard MMD components:
\begin{equation}
\begin{aligned}
\mathcal{D}
\bigl(\Sset_m\cup\{\Zv_0\},\Tset\bigr)
=
\underbrace{
\K\bigl(
\Sset_m\cup\{\Zv_0\},
\Sset_m\cup\{\Zv_0\}
\bigr)
}_{\textbf{Self term}}
\\
\mathrel{+}
\underbrace{
\left[
-2\K\bigl(
\Sset_m\cup\{\Zv_0\},\Tset
\bigr)
\right]
}_{\textbf{Cross term}}
\mathrel{+}
\underbrace{
\K(\Tset,\Tset)
}_{\textbf{Constant term}}.
\end{aligned}
\label{equations1}
\end{equation}

\paragraph{Self term.}
Using the definition of the mean product kernel in Eq.~(\ref{equation2}) of the main paper, the self term in Eq.~(\ref{equations1}) is expanded as
\begin{equation}
\begin{aligned}
\K\bigl(
\Sset_m\cup\{\Zv_0\},
\Sset_m\cup\{\Zv_0\}
\bigr)
=
\frac{m^2}{(m+1)^2}
\K(\Sset_m,\Sset_m)
\\
\mathrel{+}
\frac{2m}{(m+1)^2}
\K(\{\Zv_0\},\Sset_m)
\mathrel{+}
\frac{1}{(m+1)^2}
\K(\{\Zv_0\},\{\Zv_0\}).
\end{aligned}
\label{equations2}
\end{equation}
The three terms correspond to the $m\times m$ interactions within $\Sset_m$, the $2\times m$ cross-interactions between $\Zv_0$ and $\Sset_m$ in both orders, and the self-interaction of $\Zv_0$, respectively. Since the component kernels defined in the main paper are Gaussian, $\K(\{\Zv_0\},\{\Zv_0\})=1$. Thus,
\begin{equation}
\begin{aligned}
\K\bigl(
\Sset_m\cup\{\Zv_0\},
\Sset_m\cup\{\Zv_0\}
\bigr)
=
\frac{m^2}{(m+1)^2}
\K(\Sset_m,\Sset_m)
\\
\mathrel{+}
\frac{2m}{(m+1)^2}
\K(\{\Zv_0\},\Sset_m)
\mathrel{+}
\frac{1}{(m+1)^2}.
\end{aligned}
\label{equations3}
\end{equation}

\paragraph{Cross term.}
The cross term in Eq.~(\ref{equations1}) is expanded as
\begin{equation}
\begin{aligned}
-2\K\bigl(
\Sset_m\cup\{\Zv_0\},\Tset
\bigr)
=
-\frac{2m}{m+1}
\K(\Sset_m,\Tset)
\\
\mathrel{-}
\frac{2}{m+1}
\K(\{\Zv_0\},\Tset).
\end{aligned}
\label{equations4}
\end{equation}
The first term measures the similarity between the current set and $\Tset$ and is already fixed at this iteration, while the second measures the similarity between the candidate and $\Tset$ and is the quantity we wish to maximize.

\paragraph{Constant term.}
The constant term in Eq.~(\ref{equations1}) is
\begin{equation}
\K(\Tset,\Tset).
\label{equations5}
\end{equation}
Because $\Tset$ is fixed throughout candidate selection, this term is independent of $\Zv_0$ and will therefore be absorbed into the constant $C_m$ defined below.

\paragraph{Collecting terms.}
Substituting Eqs.~(\ref{equations3}), (\ref{equations4}), and~(\ref{equations5}) into Eq.~(\ref{equations1}) and grouping by dependence on
$\Zv_0$ gives
\begin{equation}
\begin{aligned}
\mathcal{D}
\bigl(\Sset_m\cup\{\Zv_0\},\Tset\bigr)
=
\frac{2m}{(m+1)^2}
\K(\{\Zv_0\},\Sset_m)
\\
\mathrel{-}
\frac{2}{m+1}
\K(\{\Zv_0\},\Tset)
\mathrel{+}
C_m,
\end{aligned}
\label{equations6}
\end{equation}
where
\begin{equation}
\begin{aligned}
C_m
=
\frac{m^2}{(m+1)^2}
\K(\Sset_m,\Sset_m)
\mathrel{+}
\frac{1}{(m+1)^2}
\\
\mathrel{-}
\frac{2m}{m+1}
\K(\Sset_m,\Tset)
\mathrel{+}
\K(\Tset,\Tset),
\end{aligned}
\label{equations7}
\end{equation}
contains all terms independent of $\Zv_0$. Removing $C_m$ and multiplying the remaining objective by the positive factor $(m+1)/2$ are both monotone transformations that preserve the minimizer. Hence,
\begin{equation}
\begin{aligned}
&\operatorname*{arg\,min}_{\Zv_0}
\mathcal{D}\bigl(
\Sset_m\cup\{\Zv_0\},\Tset
\bigr)
\\
&\quad=
\operatorname*{arg\,min}_{\Zv_0}
\Bigl[
\frac{m}{m+1}
\K(\{\Zv_0\},\Sset_m)
\mathrel{-}
\K(\{\Zv_0\},\Tset)
\Bigr].
\end{aligned}
\label{equations8}
\end{equation}
The candidate objective is therefore
\begin{equation}
\begin{aligned}
\operatorname*{arg\,min}_{\Zv_0}
\mathcal{D}\bigl(
\Sset_m\cup\{\Zv_0\},\Tset
\bigr)
=
\operatorname*{arg\,min}_{\Zv_0}
\mathcal{L}(\Zv_0;\Sset_m,\Tset),
\end{aligned}
\label{equations9}
\end{equation}
where
\begin{equation}
\begin{aligned}
\mathcal{L}(\Zv_0;\Sset_m,\Tset)
=
\frac{m}{m+1}
\K(\{\Zv_0\},\Sset_m)
\mathrel{-}
\K(\{\Zv_0\},\Tset),
\end{aligned}
\label{equations10}
\end{equation}
which recovers Eq.~(\ref{equation8}) of the main paper. For $m=0$, the terms involving $\Sset_m$ vanish together with the coefficient $m/(m+1)$, so the first pair simply maximizes $\K(\{\Zv_0\},\Tset)$.

\begin{figure*}[t]
\centering
\includegraphics[width=2.1\columnwidth]{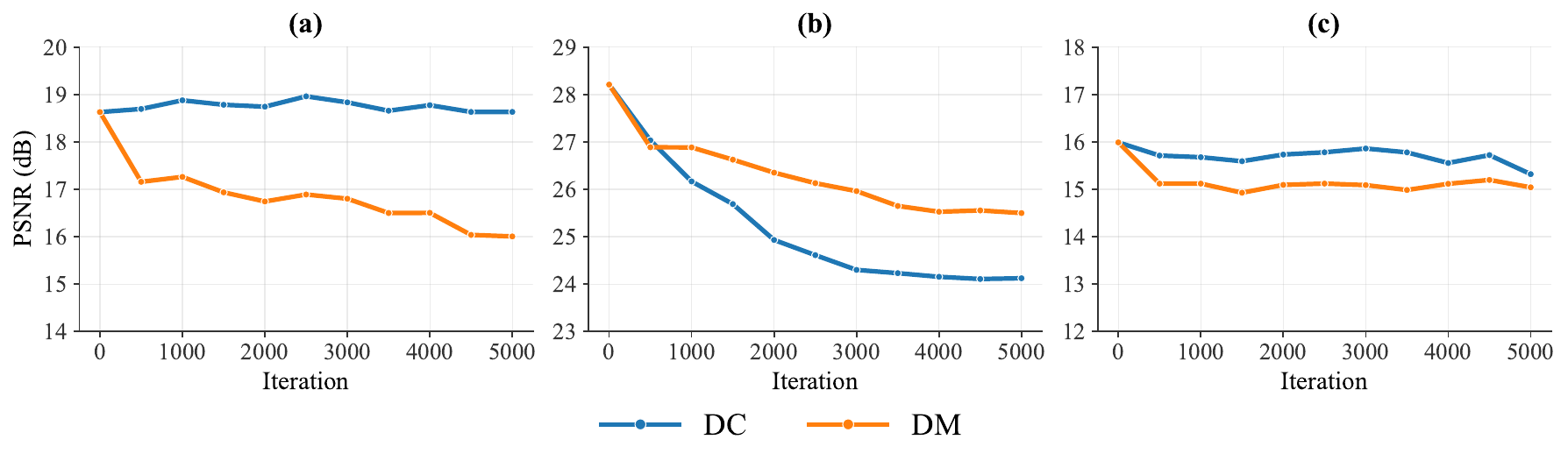}
\caption{
PSNR of ConvIR trained on the DC (blue) and DM (orange) synthetic sets at a 1\% condensation ratio, across distillation iterations on LOL, AGAN, and D-HAZE, shown in (a), (b), and (c), respectively.
}
\label{figures1}
\end{figure*}

\section{Experimental Details}\label{supp_experimental_details}

\subsection{Implementation Details}\label{supp_implementation_details}

PairFlow uses the time-conditioned U-Net architecture from \citet{ddim}.
We configure it with six input and output channels, corresponding to the channel-wise concatenation of the degraded and clean sides of a pair. We clip the gradient norm to a maximum of 1.0 during training, and apply random horizontal flipping jointly across all six channels so that the degraded and clean sides receive identical spatial transformations. We set the guidance strength to $\lambda_0 = 0.05$ for all datasets and condensation ratios. We repeat every downstream training run 5 times with seeds $42, 43, 44, 45, 46$, keeping the distilled dataset fixed, and report the mean and standard deviation across runs.

\subsection{Baseline Implementation Details}\label{supp_baseline_implementation_details}

In image restoration, each training sample comprises both a degraded image and its corresponding clean image, rather than a single image with a class label. We therefore adapt every baseline to account for both images in each pair jointly.
\paragraph{Coreset Selection.}

We evaluate Random selection, Herding~\cite{herding}, and K-Center~\cite{kcenter}, all of which select pairs directly from $\Tset$ without synthesis.
We represent each pair by concatenating the VGG16~\cite{VGG} features of its degraded and clean images, using the same feature space as the JMMD guidance in the main paper.
We run Herding as incremental mean matching and K-Center as farthest point selection in this concatenated space,
and Random selections are drawn uniformly without replacement with fixed seed 42.

\begin{figure}[t]
\centering
\includegraphics[width=1.0\columnwidth]{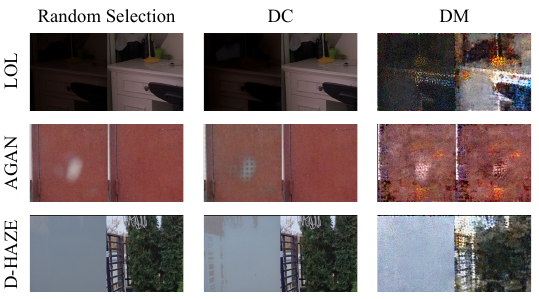}
\caption{
Qualitative comparison of synthetic pairs at the last iteration for Random selection, DC, and DM on LOL, AGAN, and D-HAZE. DC and DM are both initialized from Random selection.
}
\label{figures2}
\end{figure}

\begin{table*}[t]
\centering
\small
\setlength{\tabcolsep}{2.5pt}
\renewcommand{\arraystretch}{0.9}
\begin{tabular}{l l *{9}{c}}
\toprule
\multirow{2}{*}{Space}
& \multirow{2}{*}{Metric}
& \multicolumn{3}{c}{LOL}
& \multicolumn{3}{c}{AGAN}
& \multicolumn{3}{c}{D-HAZE} \\
\cmidrule(lr){3-5}
\cmidrule(lr){6-8}
\cmidrule(lr){9-11}
&
& 0.5\% & 1\% & 2\%
& 0.5\% & 1\% & 2\%
& 0.5\% & 1\% & 2\% \\
\midrule \midrule
\multirow{2}{*}{Latent}
& PSNR
& \underline{18.35}\spm{0.27}  & \underline{18.72}\spm{0.34}  & \underline{18.55}\spm{0.27}
& \underline{26.12}\spm{0.15}  & \underline{26.41}\spm{0.01}  & \underline{26.90}\spm{0.04}
& \underline{15.11}\spm{0.06}  & \underline{15.40}\spm{0.06}  & \textbf{15.97}\spm{0.06} \\
& SSIM
& \underline{0.726}\spm{0.002} & \underline{0.739}\spm{0.004} & \underline{0.739}\spm{0.005}
& \underline{0.806}\spm{0.007} & \underline{0.809}\spm{0.003} & \underline{0.820}\spm{0.008}
& \textbf{0.521}\spm{0.003}   & \underline{0.532}\spm{0.003} & \underline{0.548}\spm{0.005} \\
\specialrule{0.1pt}{1pt}{2pt}
\multirow{2}{*}{\textbf{Pixel}}
& PSNR
& \textbf{18.62}\spm{0.34}  & \textbf{18.73}\spm{0.29}  & \textbf{18.73}\spm{0.32}
& \textbf{27.48}\spm{0.04}  & \textbf{28.13}\spm{0.07}  & \textbf{28.61}\spm{0.07}
& \textbf{15.31}\spm{0.15}  & \textbf{15.87}\spm{0.16}  & \underline{15.82}\spm{0.19} \\
& SSIM
& \textbf{0.744}\spm{0.004} & \textbf{0.758}\spm{0.003} & \textbf{0.761}\spm{0.009}
& \textbf{0.881}\spm{0.001} & \textbf{0.888}\spm{0.001} & \textbf{0.894}\spm{0.001}
& \underline{0.508}\spm{0.009} & \textbf{0.542}\spm{0.012} & \textbf{0.549}\spm{0.008} \\
\bottomrule
\end{tabular}
\caption{
Comparison between latent-space and pixel-space synthesis.
Results are reported as the mean $\pm$ standard deviation over five runs.
The best and second-best results are highlighted in \textbf{bold} and \underline{underline}, respectively.
}
\label{tables1}
\end{table*}

\begin{table*}[t]
\centering
\small
\setlength{\tabcolsep}{2.0pt}
\renewcommand{\arraystretch}{0.9}
\begin{tabular}{l l *{9}{c}}
\toprule
\multirow{2}{*}{Method}
& \multirow{2}{*}{Metric}
& \multicolumn{3}{c}{LOL}
& \multicolumn{3}{c}{AGAN}
& \multicolumn{3}{c}{D-HAZE} \\
\cmidrule(lr){3-5}
\cmidrule(lr){6-8}
\cmidrule(lr){9-11}
&
& 0.5\% & 1\% & 2\%
& 0.5\% & 1\% & 2\%
& 0.5\% & 1\% & 2\% \\
\midrule \midrule
\multirow{2}{*}{Unguided}
& PSNR
& \underline{18.62}\spm{0.34} & \underline{18.73}\spm{0.29} & \underline{18.73}\spm{0.32}
& \underline{27.48}\spm{0.04} & \underline{28.13}\spm{0.07} & \underline{28.61}\spm{0.07}
& \underline{15.31}\spm{0.15} & \underline{15.87}\spm{0.16} & \underline{15.82}\spm{0.19} \\
& SSIM
& \underline{0.744}\spm{0.004} & \underline{0.758}\spm{0.003} & \underline{0.761}\spm{0.009}
& \underline{0.881}\spm{0.001} & \underline{0.888}\spm{0.001} & \underline{0.894}\spm{0.001}
& \underline{0.508}\spm{0.009} & \underline{0.542}\spm{0.012} & \underline{0.549}\spm{0.008} \\
\specialrule{0.1pt}{1pt}{2pt}
\multirow{2}{*}{\textbf{Guided}}
& PSNR
& \textbf{19.57}\spm{0.36} & \textbf{19.73}\spm{0.27} & \textbf{20.04}\spm{0.24}
& \textbf{27.50}\spm{0.12} & \textbf{28.41}\spm{0.05} & \textbf{28.91}\spm{0.05}
& \textbf{15.53}\spm{0.15} & \textbf{16.11}\spm{0.28} & \textbf{16.01}\spm{0.06} \\
& SSIM
& \textbf{0.752}\spm{0.002} & \textbf{0.766}\spm{0.002} & \textbf{0.775}\spm{0.002}
& \textbf{0.881}\spm{0.002} & \textbf{0.892}\spm{0.002} & \textbf{0.900}\spm{0.001}
& \textbf{0.514}\spm{0.009} & \textbf{0.553}\spm{0.014} & \textbf{0.560}\spm{0.010} \\
\bottomrule
\end{tabular}
\caption{
Comparison between unguided and JMMD-guided sampling.
Results are reported as the mean $\pm$ standard deviation over five runs.
The best and second-best results are highlighted in \textbf{bold} and \underline{underline}, respectively.
}
\label{tables2}
\end{table*}

\begin{table}[t]
\centering
\small
\setlength{\tabcolsep}{1.3pt}
\renewcommand{\arraystretch}{1.0}
\begin{tabular}{l l *{9}{c}}
\toprule
\multirow{2}{*}{Strategy}
& \multirow{2}{*}{Variant}
& \multicolumn{3}{c}{LOL}
& \multicolumn{3}{c}{AGAN}
& \multicolumn{3}{c}{D-HAZE} \\
\cmidrule(lr){3-5}
\cmidrule(lr){6-8}
\cmidrule(lr){9-11}
&
& 0.5\% & 1\% & 2\%
& 0.5\% & 1\% & 2\%
& 0.5\% & 1\% & 2\% \\
\midrule \midrule
\multirow{2}{*}{Full}
& unguided
& 14.3 & 27.5 & 37.1
& 29.8 & 45.6 & --
& 13.4 & 25.7 & 34.6 \\
& guided
& 46.8 & -- & --
& -- & -- & --
& 43.7 & -- & -- \\
\specialrule{0.1pt}{1pt}{2pt}
\multirow{2}{*}{\textbf{Greedy}}
& unguided
& 1.1 & 1.1 & 1.1
& 1.1 & 1.1 & 1.1
& 1.1 & 1.1 & 1.1 \\
& guided
& 2.2 & 2.2 & 2.2
& 2.3 & 2.3 & 2.3
& 2.2 & 2.2 & 2.2 \\
\bottomrule
\end{tabular}
\caption{
Peak GPU memory (GiB; $1\,\mathrm{GiB}=2^{30}$ bytes)
during synthetic pair sampling
under full and greedy selection strategies,
with and without proposed guidance,
measured on an NVIDIA A100 80\,GB GPU.
-- indicates that the process exceeded the available GPU
memory.
}
\label{tables3}
\end{table}

\paragraph{Dataset Distillation.}

We evaluate DC~\cite{dc}, DM~\cite{dm}, and Minimax~\cite{minimax}, all adapted to jointly optimize the degraded and clean sides of each synthetic pair.

DC and DM optimize the synthetic images directly as trainable parameters, initialized from randomly sampled real pairs and optimized with SGD for 5{,}000 iterations at a learning rate of 1.0.
For DC, we adopt ConvIR~\cite{convir} as the backbone to compute the training gradients for image restoration.
For DM, we use a randomly initialized ConvNet~\cite{convnet}, following the original DM feature extractor, to extract features at each iteration and update the synthetic images to directly match the feature distributions of the real and synthetic sets.
Optimizing the entire synthetic set at once is prohibitive, as the optimization gradient must be computed over both the network and the full synthetic set. We therefore perform updates in batches.
For DC, we compute one gradient from a real batch of 64 pairs and one gradient from a synthetic batch of 4 pairs. For DM, we extract features from a real batch of 128 pairs and the full synthetic set at each iteration.

We evaluate downstream ConvIR performance every 500 iterations for both methods. Since downstream performance does not improve monotonically with distillation iterations, as shown in Figure~\ref{figures1}, we report, for each dataset and condensation ratio, the checkpoint achieving the highest downstream PSNR, excluding the untrained initialization at iteration 0.
DC and DM optimize set-level training signals that aggregate over the entire synthetic and real sets. However, these objectives are agnostic to the spatial correspondence inherent in image restoration datasets, where each degraded image is paired pixel-to-pixel with its clean counterpart. As a result, the spatial structure progressively deteriorates over optimization iterations, leading to a decline in PSNR. Since DC and DM optimize from randomly selected real pairs, the resulting synthetic pairs retain spatial structural artifacts from this initialization, as can be observed in Figure~\ref{figures2}.
DC exhibits grid-like mosaic artifacts from directly updating pixels along the gradient, while DM degrades much more severely, losing color and structural coherence.

We adapt the Minimax objective to PairFlow by augmenting its flow matching loss with representativeness and diversity terms. Starting from a pretrained PairFlow checkpoint, we finetune for 8 epochs, following the epoch budget of the original implementation.
At each training step, we take the model's single-step endpoint estimate $\hat{\Zv}_0$ as one pseudo pair, and maintain two fixed-size memory banks of 64 real and 64 previously generated pseudo pairs, comparing pairs by cosine similarity.
The representativeness term pushes up the minimum similarity between the current pseudo pair and the real memory bank, and the diversity term penalizes the maximum similarity between the current pseudo pair and the pseudo memory bank, weighted by $\lambda_{\text{pos}}=0.002$ and $\lambda_{\text{neg}}=0.008$, respectively.
We use the same learning rate, batch size, and EMA decay as PairFlow pretraining, sampling the coreset from the generator finetuned with the Minimax objective following the same unguided sampling procedure as PairFlow, without JMMD guidance.

\begin{table}[!t]
\centering
\small
\setlength{\tabcolsep}{5.0pt}
\begin{tabular}{cl ccc}
\toprule
$\lambda_0$ & Metric & LOL & AGAN & D-HAZE \\
\midrule \midrule

\multirow{2}{*}{0}
 & PSNR
 & 18.73 {\scriptsize$\pm$0.29}
 & 28.13 {\scriptsize$\pm$0.07}
 & \underline{15.87} {\scriptsize$\pm$0.16} \\
 & SSIM
 & 0.758 {\scriptsize$\pm$0.003}
 & 0.888 {\scriptsize$\pm$0.001}
 & \underline{0.542} {\scriptsize$\pm$0.012} \\
\specialrule{0.1pt}{2pt}{2pt}

\multirow{2}{*}{0.025}
 & PSNR
 & \underline{19.05} {\scriptsize$\pm$0.41}
 & \textbf{28.43} {\scriptsize$\pm$0.10}
 & 15.12 {\scriptsize$\pm$0.18} \\
 & SSIM
 & 0.757 {\scriptsize$\pm$0.007}
 & \textbf{0.893} {\scriptsize$\pm$0.001}
 & 0.517 {\scriptsize$\pm$0.008} \\
\specialrule{0.1pt}{2pt}{2pt}

\multirow{2}{*}{\textbf{0.05}}
 & PSNR
 & \textbf{19.73} {\scriptsize$\pm$0.27}
 & \underline{28.41} {\scriptsize$\pm$0.05}
 & \textbf{16.11} {\scriptsize$\pm$0.28} \\
 & SSIM
 & \textbf{0.766} {\scriptsize$\pm$0.002}
 & \underline{0.892} {\scriptsize$\pm$0.002}
 & \textbf{0.553} {\scriptsize$\pm$0.014} \\
\specialrule{0.1pt}{2pt}{2pt}

\multirow{2}{*}{0.075}
 & PSNR
 & 18.86 {\scriptsize$\pm$0.28}
 & 28.35 {\scriptsize$\pm$0.12}
 & 15.34 {\scriptsize$\pm$0.11} \\
 & SSIM
 & \underline{0.759} {\scriptsize$\pm$0.004}
 & 0.892 {\scriptsize$\pm$0.002}
 & 0.530 {\scriptsize$\pm$0.010} \\
\specialrule{0.1pt}{2pt}{2pt}

\multirow{2}{*}{0.1}
 & PSNR
 & 18.89 {\scriptsize$\pm$0.31}
 & 28.16 {\scriptsize$\pm$0.21}
 & 15.30 {\scriptsize$\pm$0.18} \\
 & SSIM
 & 0.757 {\scriptsize$\pm$0.004}
 & 0.890 {\scriptsize$\pm$0.003}
 & 0.537 {\scriptsize$\pm$0.009} \\

\bottomrule
\end{tabular}
\caption{Hyperparameter settings for $\lambda_0$. Results are reported as the mean $\pm$ standard deviation over five runs.
The best and second-best results are highlighted in \textbf{bold} and \underline{underline}, respectively.}
\label{tables4}
\end{table}

\begin{table}[t]
\centering
\small
\setlength{\tabcolsep}{1.5pt}
\renewcommand{\arraystretch}{0.9}
\begin{tabular}{l *{9}{c}}
\toprule
\multirow{2}{*}{Method}
& \multicolumn{3}{c}{LOL}
& \multicolumn{3}{c}{AGAN}
& \multicolumn{3}{c}{D-HAZE} \\
\cmidrule(lr){2-4}
\cmidrule(lr){5-7}
\cmidrule(lr){8-10}
& 0.5\% & 1\% & 2\%
& 0.5\% & 1\% & 2\%
& 0.5\% & 1\% & 2\% \\
\midrule \midrule
DC
& 56.9 & 57.0 & 57.1
& 57.0 & 57.1 & 57.3
& 56.9 & 57.0 & 57.1 \\
\specialrule{0.1pt}{1pt}{2pt}
DM
& 13.1 & 16.9 & 35.4
& 19.3 & 34.6 & 68.8
& 13.1 & 16.6 & 33.5 \\
\specialrule{0.8pt}{1pt}{2pt}
Minimax$^{*}$
& 1.1 & 1.1 & 1.1
& 1.1 & 1.1 & 1.1
& 1.1 & 1.1 & 1.1 \\
\specialrule{0.1pt}{1pt}{2pt}
\textbf{Proposed}
& 2.2 & 2.2 & 2.2
& 2.3 & 2.3 & 2.3
& 2.2 & 2.2 & 2.2 \\
\bottomrule
\end{tabular}
\caption{
Peak GPU memory (GiB; $1\,\mathrm{GiB}=2^{30}$ bytes)
required to construct a compact dataset at each condensation
ratio, measured on an NVIDIA A100 80\,GB GPU.
$^{*}$Minimax objective adapted to the PairFlow generator.
}
\label{tables5}
\end{table}

\section{Extended Experimental Results}\label{supp_extended_experimental_results}

\subsection{Ablation Studies}\label{supp_ablation_studies}

\paragraph{Spatial Correspondence.}

Table~\ref{tables1} compares pixel-space and latent-space pair generation across all datasets and condensation ratios. The latent variant uses a DiT~\cite{dit} to model the concatenated pair in latent space and decodes each side back to pixels, while PairFlow models the concatenated pair directly in pixel space. The main paper discusses the importance of preserving spatial correspondence between the degraded and clean sides at a 1\% condensation ratio, and this table extends the comparison to the full range of ratios. The results indicate that the pixel-space design is a reasonable choice across most settings.

\paragraph{Joint Distribution Matching.}

Table~\ref{tables2} shows the effect of the proposed JMMD-guided sampling across all condensation ratios. The main paper reports this comparison only at a 1\% ratio. The results show that the proposed JMMD matching generally improves the restoration performance of models trained on the distilled set across datasets and ratios. This confirms that jointly matching the representativeness of both the degraded and clean sides is effective.

\paragraph{Greedy Selection.}

Table~\ref{tables3} compares the peak GPU memory of the full and greedy selection strategies during sampling. As discussed in the main paper, JMMD operates at the set level, making joint optimization over the entire set computationally prohibitive. The full strategy confirms this in practice, exceeding the available memory in most guided settings. The greedy strategy reduces the memory to at most 2.3\,GiB regardless of the dataset or condensation ratio, demonstrating that greedy selection is an effective approach to make JMMD-guided sampling practically feasible.

\paragraph{Guidance Strength.}

Table~\ref{tables4} compares five values of $\lambda_0$. We use $\lambda_0=0.05$, which achieves the best results on LOL and D-HAZE and the second-best results on AGAN.

\subsection{Computational Budget Analysis}\label{supp_computational_budget_analysis}

\paragraph{Memory Cost.}

Table~\ref{tables5} reports the peak GPU memory required whenever a compact dataset is constructed for a given condensation ratio. DC and DM directly optimize the synthetic pairs for a predetermined ratio. They do not produce a reusable model, so the complete distillation process must be restarted when a different ratio is required. The values reported for DC and DM therefore correspond to the peak memory of the full distillation process. DC requires approximately 57\,GiB at every ratio, whereas the memory required by DM increases with the number of synthetic pairs and reaches 68.8\,GiB at a 2\% ratio on AGAN. Minimax and PairFlow first train PairFlow once for each dataset with a peak memory of 45.3\,GiB. Minimax additionally finetunes the trained model with a peak memory of 20.8\,GiB. These preparation stages are shared across condensation ratios and are therefore not included in Table~\ref{tables5}. Once the model has been prepared, constructing a compact dataset at a new ratio requires only sampling. This stage uses 1.1\,GiB for Minimax and between 2.2 and 2.3\,GiB for PairFlow.

\paragraph{Time Cost.}

We do not compare training time with DC and DM because, as shown in Figure~\ref{figures1}, their performance degrades with prolonged optimization, making a fair comparison difficult. PairFlow is trained for $10^5$ iterations, which takes approximately 14 hours.
Minimax requires an additional finetuning stage, taking approximately 45 minutes on D-HAZE, 1 hour 15 minutes on LOL, and 2 hours on AGAN. At sampling time, Minimax generates one pair in approximately 1 second, while the proposed method with JMMD guidance requires approximately 3 seconds per pair.

\begin{figure*}[p]
\centering
\includegraphics[width=2.1\columnwidth]{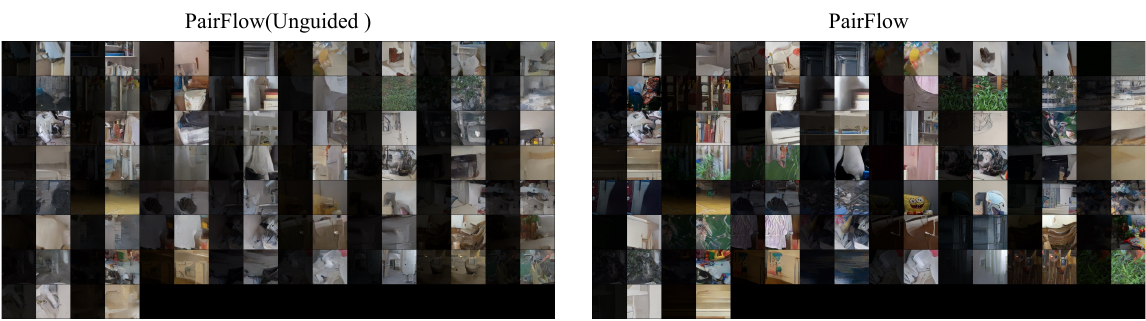}
\caption{
Qualitative comparison of synthetic pairs generated by PairFlow with and without JMMD guidance on LOL.
}
\label{figures3}
\end{figure*}
\begin{figure*}[p]
\centering
\includegraphics[width=1.8\columnwidth]{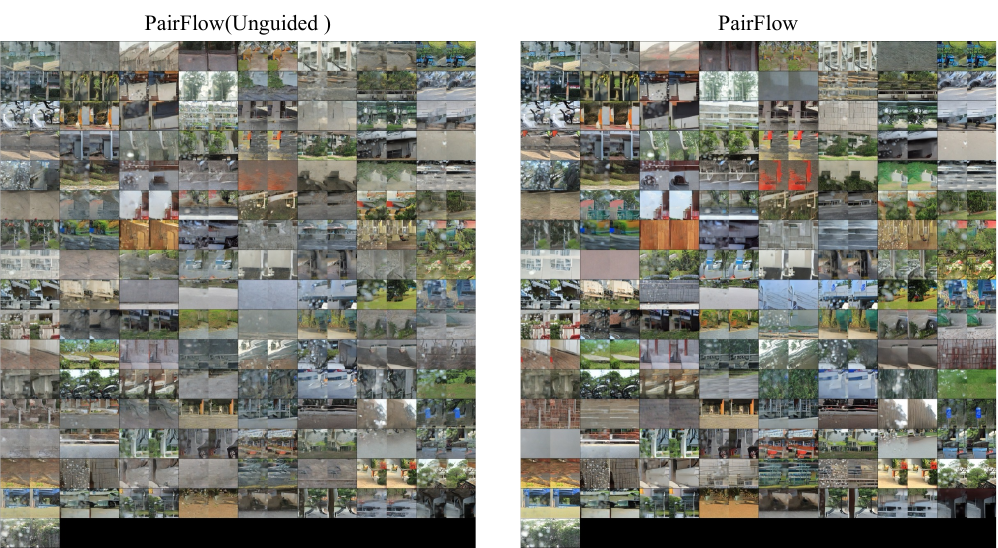}
\caption{
Qualitative comparison of synthetic pairs generated by PairFlow with and without JMMD guidance on AGAN.
}
\label{figures4}
\end{figure*}
\begin{figure*}[p]
\centering
\includegraphics[width=2.1\columnwidth]{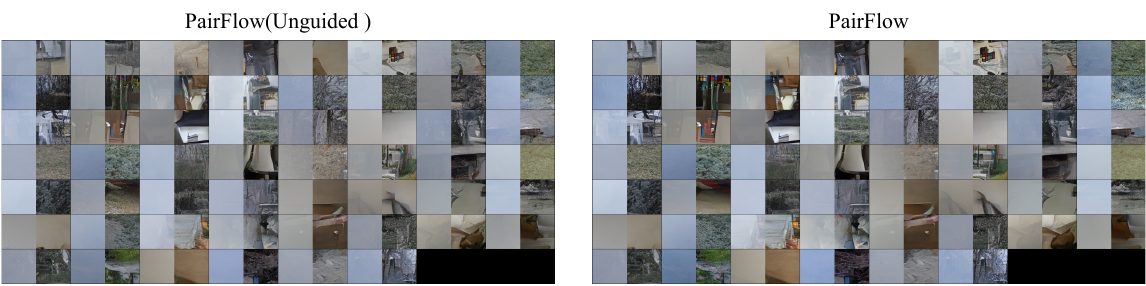}
\caption{
Qualitative comparison of synthetic pairs generated by PairFlow with and without JMMD guidance on D-HAZE.
}
\label{figures5}
\end{figure*}

\subsection{Qualitative Results}\label{supp_qualitative_results}

We further visualize our distilled datasets in Figures~\ref{figures3}--\ref{figures5} at a 1\% condensation ratio, presenting our proposed method with and without the guidance mechanism. Comparing the two variants across all datasets, the guided results consistently exhibit notably greater diversity in both color and structural variations, suggesting that the guidance mechanism effectively encourages the generator to explore a broader range of degradations rather than collapsing to a narrow subset.

\end{document}